%% file: main.tex
\documentclass[10pt,twocolumn,letterpaper]{article}
\usepackage[pagenumbers]{iccv}
\input{preamble}

\definecolor{iccvblue}{rgb}{0.16,0.36,0.56}
\usepackage[breaklinks,colorlinks,allcolors=iccvblue]{hyperref}
\hypersetup{pdftitle={How Small a Change Can We Trust in the Dark? Differential Gaussian Splatting for Deformation Monitoring},pdfauthor={},pdfsubject={Preprint}}
\title{How Small a Change Can We Trust in the Dark?\\
Differential Gaussian Splatting for Deformation Monitoring}
\input{authors}
\date{}
\begin{document}
\maketitle
\input{sec/0_abstract}
\input{sec/1_intro}
\input{sec/2_related}
\input{sec/3_method}
\input{sec/4_setup}
\input{sec/5_geometry}
\input{sec/6_monitoring}
\input{sec/7_discussion}

{\small
\bibliographystyle{ieeenat_fullname}
\bibliography{main}
}
\end{document}

%% file: preamble.tex
\usepackage{graphicx}
\usepackage{amsmath}
\usepackage{amssymb}
\usepackage{booktabs}
\usepackage{array}
\usepackage{multirow}
\usepackage{xspace}
\usepackage{tikz}
\usetikzlibrary{arrows.meta,positioning,fit,calc,backgrounds}

%% file: authors.tex
\DeclareMathSizes{8.5}{8}{6}{5}
\newcommand{\preprintNames}{Shaoqiu Lyu, Yuanhang Yan, Bingze Li, Hanyang Xu, Muzhi Wang, Guofang Lyu}
\hypersetup{pdfauthor={\preprintNames}}
\makeatletter
\patchcmd{\@maketitle}{\vskip .375in}{\vskip 0pt}{}{}
\patchcmd{\@maketitle}{\vspace*{24pt}}{\vspace*{5.36pt}}{}{}
\patchcmd{\@maketitle}{\vspace*{12pt}}{\vspace*{-3pt}}{}{}
\patchcmd{\@maketitle}{\null}{\null\vspace*{-17pt}}{}{}
\makeatother
\newcommand{\authorContact}[2]{\href{mailto:#2}{\footnotesize\sffamily #2}}
\newcommand{\authorBlock}{%
  \begin{minipage}[t]{0.975\textwidth}
  \centering
  \large
  Shaoqiu Lyu$^{1,*}$\hspace{.62em}
  Yuanhang Yan$^{2,*}$\hspace{.62em}
  Bingze Li$^{3,*}$\hspace{.62em}
  Hanyang Xu$^{4}$\hspace{.62em}
  Muzhi Wang$^{5}$\hspace{.62em}
  Guofang Lyu$^{6,\dagger}$\par
  \vspace{3pt}
  \small
  {\fontsize{8.5}{9.16667}\selectfont
  \begin{tabular}{@{}r@{\,}l@{\quad}l@{}}
  $^{1}$&School of Computer Science and Engineering, University of New South Wales&\authorContact{1}{lyushaoqiu1998@gmail.com}\\
  $^{2}$&School of Minerals and Energy Resources Engineering, University of New South Wales&\authorContact{2}{yyh020319@gmail.com}\\
  $^{3}$&Faculty of Information Technology, Monash University&\authorContact{3}{bingze40@gmail.com}\\
  $^{4}$&Department of Data and Systems Engineering, The University of Hong Kong&\authorContact{4}{xuhasenyangyang@icloud.com}\\
  $^{5}$&Faculty of Computer Science \& Information Technology, University Malaya, Kuala Lumpur, Malaysia&\authorContact{5}{wmz030828@126.com}\\
  $^{6}$&College of Artificial Intelligence and Automation, Hohai University&\authorContact{6}{hhulgf@hhu.edu.cn}
  \end{tabular}}\par
  \vspace{2pt}
  $^{*}$These authors contributed equally and share first authorship.\qquad
  $^{\dagger}$Corresponding author.
  \end{minipage}%
}
\author{\authorBlock}

%% file: sec/0_abstract.tex
\begin{abstract}
Repeated surveys of tunnels, mines, sewers and other dark confined spaces must detect centimetre-scale surface change, yet a camera that carries its own lamp sees every surface under an illumination that moves with it, and no two reconstructions of the same unchanged surface agree.
We ask how small a change multi-epoch Gaussian splatting can detect in such conditions, and what sets that limit.
Borrowing the level-of-detection and repeatability concepts of geodetic deformation analysis and metrology, we treat change estimation as a measurement: every displacement is paired with a detection threshold calibrated on zero-change revisits.
Our framework, Diff-GS, freezes a metric reference reconstruction, lets later epochs move each Gaussian only along its reference normal while absorbing changes of appearance and lamp, registers revisits from stereo images alone, and calibrates local thresholds; it applies to different Gaussian backbones, including one with a physically modelled lamp.
On a new UE5 benchmark of seven tunnel types with millimetre ground truth and held-out revisit paths, Diff-GS detects 20\,mm wall changes on 88--93\% of a wide-tunnel wall and 10\,mm changes on 91--92\% of a narrow-tunnel wall, at false-alarm rates below 4\%.
With the same backbone, differencing independent reconstructions detects 15--31\%, and point-cloud and TSDF M3C2 baselines built from the same stereo depth detect none.
Registration contributes only 1--3\,mm; detection is governed by how stable the tail of the zero-change error is across revisits, so that neither single-epoch accuracy, per-point noise nor amplitude recovery predicts it.
\end{abstract}

%% file: sec/1_intro.tex
\section{Introduction}
\label{sec:intro}

\begin{figure}[t]
\centering
\includegraphics[width=\linewidth]{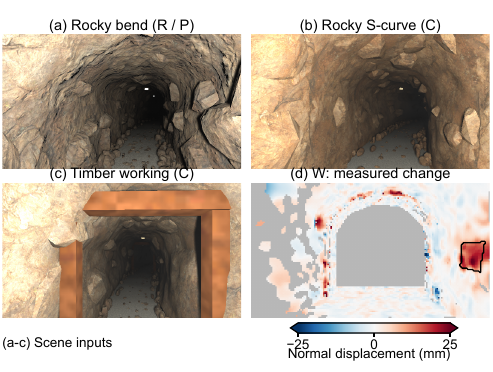}
\caption{(a--c) Rough-rock and timber-supported scenes (reconstruction in \cref{fig:qualitative}). (d) Tunnel W: measured normal displacement of a 20\,mm wall bump after a revisit along a different path (one optimization run). Black: evaluation core; gray: invalid. Panel (d) shows the light-aware variant Diff-GS-L on development path V (seed 101, 83\%).}
\label{fig:teaser}
\end{figure}

Tunnels, mines, sewers and caves deform slowly: walls converge, roofs sag and floors heave.
Surveying such change today relies on laser scanners or total stations; a stereo camera that carries its own lamp is far cheaper, and 3D Gaussian Splatting (3DGS)~\cite{kerbl20233d} turns its video into a dense model in minutes.
Using a radiance field as a \emph{measuring instrument} rather than a view synthesizer, however, raises a question that vision research has rarely asked: \emph{how small a change between two surveys can be trusted, and what sets that limit?}

Three effects can masquerade as deformation.
The lamp moves with the camera, so surface brightness varies from view to view, violating the appearance consistency of radiance fields~\cite{mildenhall2020nerf,kerbl20233d}.
A reconstruction is the outcome of a stochastic, non-convex fit: differencing two independent reconstructions of an unchanged wall leaves 8--14\,mm of apparent displacement even with a state-of-the-art surface method (\cref{sec:exp_joint}).
And a revisit never reproduces the first survey: a different path changes the viewpoints and, with them, the illumination of every surface point.

DarkGS~\cite{zhang2024darkgs} and SunFaded~\cite{chang2026sunfaded} model a camera-mounted light in 3DGS, and endoscopic methods use the decline of a co-located light as a depth cue~\cite{batlle2023lightneus,kaleta2025prendo}, but they are evaluated by rendering quality or at organ scale.
Multi-epoch Gaussian splatting detects objects that appear, disappear or move~\cite{lu20243dgscd,ackermann2025clsplats,huang2026syngs}, not small displacements and their uncertainty.
Geodetic deformation analysis has long treated change as a measurement, pairing each distance with a level of detection~\cite{lague2013m3c2,winiwarter2021m3c2ep} and defining displacement relative to a stable datum~\cite{caspary1987concepts}, but it presupposes a sensor with a known error model.
For radiance fields in the dark that error model is unknown, and we show that it depends on the acquisition itself.

We therefore pose monitoring as estimating, per surface point, a normal displacement \emph{together with} a detection threshold measured on zero-change revisits under identical and under changed acquisition conditions, the repeatability and intermediate-precision conditions of metrology~\cite{jcgm2012vim}.
Our framework, Diff-GS (\cref{fig:pipeline}), freezes a metric reference reconstruction, lets each Gaussian of a later epoch move only along its reference normal, absorbs changes of appearance or lamp per epoch, registers revisits from stereo images alone, and calibrates local thresholds.
It is independent of the Gaussian backbone; we instantiate it with a planar surface backbone~\cite{chen2024pgsr} and with a light-aware backbone that renders a physically modelled near-field lamp (Diff-GS-L).
A UE5~\cite{ue5} benchmark of seven tunnel types with millimetre ground truth, injected deformations, calibration paths and held-out revisit paths isolates each error source.

On held-out paths, Diff-GS detects 20\,mm wall changes on 88--93\% of a wide-tunnel wall and 10\,mm changes on 91--92\% of a narrow-tunnel wall at false-alarm rates below 4\%.
Single-epoch accuracy does not predict this.
With the same backbone and inputs, differencing independent reconstructions detects 15--31\%, and point-cloud and TSDF baselines with M3C2~\cite{lague2013m3c2} recover the amplitude but detect none of the changes.
Nor does per-point noise: Diff-GS-L has the lowest zero-change error but detects only 30--42\% on the wide-tunnel wall, because its calibrated error tail varies across revisits and inflates its threshold.
Registration is not the bottleneck (1--3\,mm), lamp changes are absorbed by both variants, and the remaining pseudo-change of the light-aware variant is set by the revisit viewpoint and does not transfer between paths.

\noindent In summary, our contributions are:
\begin{itemize}
\item \textbf{A measurement formulation} of radiance-field change that pairs every displacement with a detection threshold calibrated under changed acquisition, transferring level-of-detection, repeatability and datum concepts from geodesy and metrology; it applies to any repeat survey whose light travels with the camera.
\item \textbf{Diff-GS}, a backbone-agnostic differential estimator with calibrated detection, instantiated with a planar surface backbone and with a light-aware backbone that models the near-field lamp and corrects a direction-dependent stereo bias.
\item \textbf{A benchmark} with millimetre ground truth, calibration and held-out revisit paths in two tunnels, and a protocol that reports detection at a calibrated false-alarm rate alongside amplitude recovery and zero-change noise.
\item \textbf{An analysis of detection limits} showing that neither single-epoch accuracy, per-point noise nor amplitude recovery predicts detection, that the limit follows the local threshold (between 10 and 20\,mm on a wide-tunnel wall, between 5 and 10\,mm on a narrow one), and that global deformation requires a stable datum.
\end{itemize}

%% file: sec/2_related.tex
\section{Related Work}
\label{sec:related}

\paragraph{Radiance fields under a co-moving light.}
NeRF~\cite{mildenhall2020nerf} and 3DGS~\cite{kerbl20233d} model appearance under fixed illumination; methods for photo collections relax this with per-image appearance codes~\cite{martinbrualla2021nerfw,kulhanek2024wildgaussians}, which cannot represent a light that moves with the camera.
Reflectance-field and inverse-rendering methods with a co-located flash~\cite{bi2020nrf,zhang2022iron} recover object shape and materials.
DarkGS~\cite{zhang2024darkgs} calibrates a camera-mounted lamp (radiant intensity, fall-off and ambient term) and builds relightable Gaussians for robots exploring the dark, with metric scale recovered by a learnable factor.
SunFaded~\cite{chang2026sunfaded} separates the co-moving illumination from the unlit appearance with tile-based shading and an illumination-weighted loss, and refines geometry with a learned geometric prior.
DLG-GS~\cite{dlggs2026} studies dynamic illumination in weak-texture tunnel scenes.
We use such a model in one instance of our framework and compare it with a backbone that absorbs illumination changes into per-epoch appearance.

\paragraph{Illumination decline as a geometric cue.}
In endoscopy the light source is next to the camera, and the inverse-square decline of brightness constrains depth~\cite{batlle2023lightneus}; PR-ENDO~\cite{kaleta2025prendo} brings a physically based, relightable model into 3DGS.
Underwater robots carry their own lights, and Relative Illumination Fields~\cite{she2025rif} attach an illumination field to the camera alongside a scattering medium.
Our tunnels are larger (metres rather than centimetres), lack scattering, and require metric accuracy over long, self-occluding corridors.

\paragraph{Surface reconstruction with Gaussians.}
2DGS~\cite{huang20242d} and GOF~\cite{yu2024gof} extract surfaces from flattened Gaussians or their opacity field; PGSR~\cite{chen2024pgsr} renders unbiased plane depth and adds single- and multi-view geometric consistency.
They are evaluated on single captures; we use PGSR as the reference backbone of a multi-epoch estimator and show that its single-epoch accuracy does not carry over to differencing.

\paragraph{Low-light reconstruction.}
RawNeRF~\cite{mildenhall2022rawnerf}, Aleth-NeRF~\cite{cui2024aleth} and Luminance-GS~\cite{cui2025luminance} handle noisy or poorly exposed images under ambient light.
They target view synthesis and do not use the geometry of a moving light source.

\paragraph{Change detection with radiance fields.}
3DGS-CD~\cite{lu20243dgscd}, CL-Splats~\cite{ackermann2025clsplats} and SynGS~\cite{huang2026syngs} localize objects that are added, removed or moved between captures and update the scene accordingly.
They answer \emph{whether} something changed at object scale; we ask \emph{by how much} a surface moved and \emph{how small} a change can be trusted.

\paragraph{Deformation analysis and measurement uncertainty.}
Point-cloud change detection in geodesy reports, for every point, a distance and a level of detection derived from roughness and registration error (M3C2~\cite{lague2013m3c2}), refined by error propagation in M3C2-EP~\cite{winiwarter2021m3c2ep}; classical deformation analysis further defines displacement relative to a datum of points tested for stability~\cite{caspary1987concepts}.
Metrology separates repeatability, under identical conditions, from precision under changed conditions~\cite{jcgm2012vim}.
A recent study compares change quantification from NeRF and 3DGS exports with multi-view stereo and laser scanning~\cite{winiwarter2025jisdm}.
These tools assume a known sensor error model; for radiance fields in the dark we measure it.

%% file: sec/3_method.tex
\begin{figure*}[t]
\centering
\begin{tikzpicture}[
  font=\footnotesize, node distance=4mm and 4.5mm,
  box/.style={draw, rounded corners=2pt, align=center, minimum height=9mm, inner sep=3pt, fill=#1},
  box/.default=white,
  arr/.style={-{Stealth[length=2mm]}, thick}]
\node[box=gray!10] (v1) {Epoch 1\\stereo video};
\node[box=blue!8, right=of v1] (sfm) {SfM + stereo BA\\metric scale, origin};
\node[box=blue!8, right=of sfm] (ref) {Metric reference Gaussians\\surface (PGSR) or light-aware\\backbone (\cref{sec:reference})};
\node[box=gray!10, right=8mm of ref] (cal) {Zero-change\\revisits};
\node[box=gray!10, below=7mm of v1] (vk) {Epoch $k$\\stereo video};
\node[box=orange!12, right=of vk] (reloc) {Relocalize to\\epoch-1 map (\cref{sec:reg})};
\node[box=orange!12, right=of reloc] (joint) {Differential fit: geometry frozen,\\displacement $\delta^k$ along $\mathbf n$, appearance\\or lamp absorbed per epoch (\cref{sec:diff})};
\node[box=green!10, right=of joint] (out) {Surface change $+$\\calibrated local\\threshold (\cref{sec:detect})};
\draw[arr] (v1) -- (sfm); \draw[arr] (sfm) -- (ref);
\draw[arr] (vk) -- (reloc); \draw[arr] (reloc) -- (joint); \draw[arr] (joint) -- (out);
\draw[arr] (sfm.south) -- (reloc.north);
\draw[arr] (ref.south) -- (joint.north);
\draw[arr] (cal.south) -- (out.north);
\end{tikzpicture}
\caption{Overview of Diff-GS. The first epoch defines the metric frame and a reference Gaussian model. Each later epoch is registered to the first from stereo images alone; only a displacement along the reference normal may differ between epochs, while changes of appearance or lamp are absorbed per epoch. Every displacement is reported with a detection threshold calibrated on zero-change revisits.}
\label{fig:pipeline}
\end{figure*}
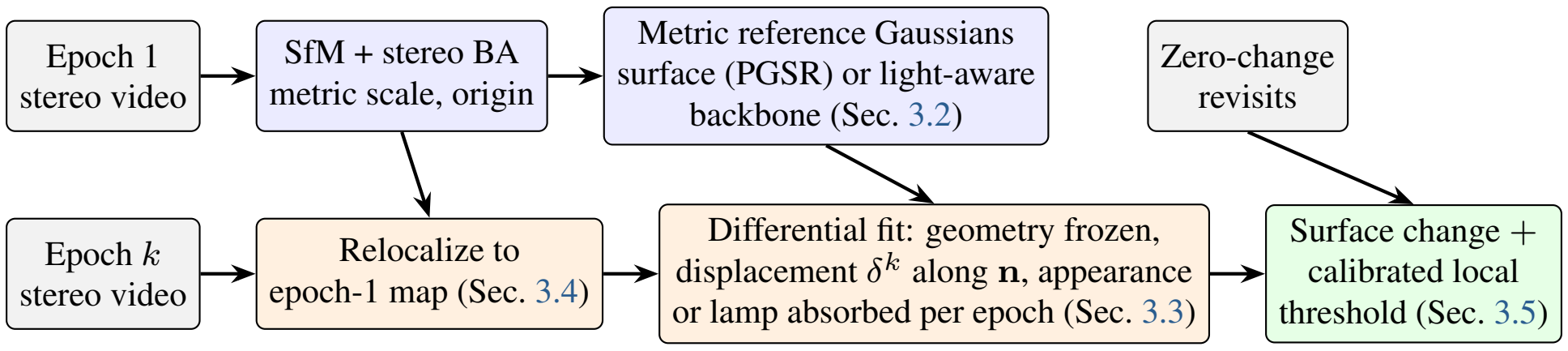

\section{Method}
\label{sec:method}

\paragraph{Setting.}
A stereo camera (baseline 20\,cm) carries a lamp that dominates the illumination.
An epoch is one walk through the tunnel, giving a stereo video $\{I^k_t\}$.
The first left camera of epoch~1 defines the origin and axes; later epochs follow roughly the same route, but their path, height and heading may differ, and no pose is given.
Camera intrinsics and stereo extrinsics are calibrated beforehand; the light-aware backbone additionally uses a calibrated lamp offset and photometric model.

\subsection{Change as a measurement}
\label{sec:formulation}
For every sample point $\mathbf x_j$ of the reference surface we estimate the displacement $d^k_j$ along the reference normal between epoch~1 and epoch~$k$, and we decide whether it is a real change.
Following the level of detection of geodetic change analysis~\cite{lague2013m3c2}, the decision compares the mean displacement $\bar d^k_j$ over a neighbourhood with a local threshold $\tau_j$: the change is flagged if $|\bar d^k_j|>\tau_j$.
Unlike M3C2, we do not derive $\tau_j$ from an assumed error model but measure it: $\tau_j$ is chosen so that, on unchanged surfaces revisited under realistic conditions, at most a fraction $\alpha$ of neighbourhoods is flagged (\cref{sec:detect}).
We distinguish revisits under identical conditions (repeatability) from revisits along a different path (intermediate precision)~\cite{jcgm2012vim}, and always report detection together with amplitude recovery and zero-change error, since each alone is misleading.

\subsection{Metric reference reconstruction}
\label{sec:reference}
The framework requires a reference model with metric scale and a stable normal $\mathbf n_i$ per Gaussian.

\paragraph{Stereo supervision.}
\label{sec:stereo}
Semi-global matching (SGM)~\cite{hirschmuller2008sgm} on each rectified stereo pair gives a depth map that initializes the Gaussians and supervises rendered depth with a smooth $L_1$ loss ($\beta=0.05$\,m, weight 0.1) on left--right-consistent pixels with $0.35<z<10$\,m; the 20\,cm baseline provides metric scale.
SGM depth in tunnels is biased in a direction-dependent way: floors are estimated too far and roofs too close.
We attribute this to the smoothness penalties of SGM, which favour piecewise-constant disparity and are violated by the strongly slanted floor and roof seen from a forward-moving camera, and reduce $P_1/P_2$ from 200/800 to 50/200 for a $5\times5$ block (\cref{sec:exp_stereo}).

\paragraph{Surface backbone (Diff-GS).}
Our main instance uses PGSR~\cite{chen2024pgsr}: flattened Gaussians whose shortest axis defines $\mathbf n_i$ and whose local plane gives an unbiased depth, trained with photometric, single-view normal, multi-view photometric (NCC) and multi-view geometric consistency losses, plus the stereo depth loss above.
It starts from 10{,}000 stereo points without densification and is trained for 6{,}000 steps.

\paragraph{Light-aware backbone (Diff-GS-L).}
\label{sec:formation}
Here each Gaussian carries an albedo $\rho_i$ and a normal $\mathbf n_i$ instead of a free colour.
We rasterize alpha-weighted albedo $\bar\rho=\sum_i w_i\rho_i$, opacity $a=\sum_i w_i$, normals and local-plane depth with the blending weights of 3DGS~\cite{kerbl20233d}, and shade per pixel at the reconstructed surface point.
For lamp position $\mathbf l_t=T_t\mathbf o_\ell$, the prediction is
\begin{equation}
\hat I_t(\mathbf u)=a b_{\rm amb}+\bar\rho L_0 I_t^\ell S(c)A(d)
\frac{[\mathbf n\cdot\boldsymbol\ell]_+}{d^2},
\label{eq:formation}
\end{equation}
where $d=\max(\|\mathbf l_t-\mathbf x\|,0.2\,\mathrm m)$, $\boldsymbol\ell=(\mathbf l_t-\mathbf x)/d$, $c$ is the lamp-axis cosine, $I_t^\ell$ the relative lamp intensity, $S$ and $A$ calibrated angular and radial attenuation, and $b_{\rm amb}$ a residual ambient term.
Brightness thus constrains distance and orientation~\cite{batlle2023lightneus,zhang2024darkgs}.
The model uses the same stereo initialization, supervision and budget.
On real images, the light model reduces the depth error on LUCES-MV~\cite{logothetis2024lucesmv} by 8--42\% and raises heldout PSNR on DarkGS lab1~\cite{zhang2024darkgs} from 23.5 to 32.7\,dB over view-dependent appearance.

\subsection{Differential estimation}
\label{sec:diff}
Reconstructing each epoch independently and subtracting combines two reconstruction errors, each with its own offset.
Instead, we freeze the scale, rotation and opacity of the reference Gaussians and let each move only along its reference normal:
\begin{equation}
\begin{aligned}
\boldsymbol\mu^k_i&=\boldsymbol\mu_i+(b_i+\delta^k_i)\mathbf n_i,\qquad \delta^1_i=0,\\
|b_i|&\le0.25\,\mathrm m,\qquad |b_i+\delta^k_i|\le0.25\,\mathrm m.
\end{aligned}
\label{eq:diff}
\end{equation}
Everything else that may differ between surveys is treated as a nuisance to be absorbed, not as geometry.
Diff-GS keeps the reference fixed ($b_i=0$) and, for each revisit, optimizes the 10{,}000 scalars $\delta^k_i$ together with a per-epoch copy of the spherical-harmonic appearance, initialized from the reference, using the losses of the backbone for 3{,}000 updates.
Diff-GS-L keeps albedo fixed and explains appearance changes physically: each epoch is rendered with its own lamp pose $\mathbf l^k_t$ and a free lamp intensity in \cref{eq:formation}; $b_i$ and $\delta^k_i$ are refined jointly on both epochs for 3{,}000 updates.
In both cases we read the change on the \emph{rendered surface}: at fixed sample points of the reference surface we intersect the reference normal with the rendered depth of both epochs.
Thresholding the parameters $\delta_i$ directly is unreliable because many Gaussians contribute little to the visible surface: at a zero-change-calibrated cutoff they flag 11 of 414 samples of a 20\,mm bump.
Neither variant uses displacement priors, which lower zero-change noise but shrink true change.

\subsection{Vision-only cross-epoch registration}
\label{sec:reg}
Epoch~1 is reconstructed with COLMAP~\cite{schoenberger2016sfm} using a rigid two-camera rig with the known baseline, which fixes metric scale; the first left camera is set to the identity.
For each stereo pair of epoch~$k$ we retrieve the 16 most similar reference images, lift feature matches to 2D--3D correspondences in the reference map, and estimate the rig pose with RANSAC~\cite{fischler1981ransac} followed by robust stereo refinement against the fixed map.
No IMU, trajectory prior or frame correspondence is used; the lamp pose follows from the camera pose and the calibrated offset.
Because all epochs are expressed in the same reference map, errors of that map are shared and largely cancel in the difference (\cref{sec:exp_reg}).

\subsection{Calibrated detection}
\label{sec:detect}
For each sample we average the surface displacement over the samples within a 10\,cm radius (at least five) and compare its magnitude with a local threshold.
The threshold is the 95th percentile ($\alpha=5\%$) of the same statistic on separate zero-change revisits along two calibration paths, with paths and optimization runs weighted equally, computed per spatial stratum (surface patch, normal direction and depth layer).
Every method is calibrated on its own outputs, and thresholds are frozen before any test path is evaluated.

%% file: sec/4_setup.tex
\section{Synthetic Benchmark and Protocol}
\label{sec:setup}

\paragraph{Scenes.}
All scenes are rendered in Unreal Engine~5~\cite{ue5} with exact geometry and camera and lamp poses.
The benchmark has seven tunnels: four wide ones (straight, 30\,m; single bend W, 36\,m; S-curve, 48\,m; U-turn, 48\,m) and three rough narrow ones (narrow bend R, 32\,m; narrow S-curve, 42\,m; low working with timber supports, 28\,m); a short channel is used for the illumination ablation.
A capture has 160 images (80 stereo pairs) at 640$\times$360.

\paragraph{Geometry.}
On 12 fixed camera-A test views per tunnel we report the median and 90th percentile (P90) of the absolute camera-$z$ depth error over valid predictions, with coverage, the fraction of the target region with a valid prediction; missing predictions never count as zero error.
A further 84 sealed test pose pairs were scored once, after all models were fixed.

\paragraph{Deformation and revisits.}
We inject smooth bumps of 5, 10 and 20\,mm into a $0.6\times0.5$\,m core of a side wall of the wide tunnel W (414 multi-view samples) and into a side wall of the narrow tunnel R (336 samples); further regions of W are the roof (120), floor (355) and opposite wall (1{,}216), with roof sag, floor heave and wall bumps.
Second epochs follow either the same path or paths that vary along the way, with the lamp and both cameras moving as one rigid body (lateral offset up to $\pm10$\,cm, height $\pm3$\,cm, yaw $\pm2^\circ$).
In each tunnel, two such paths (CAL1, CAL2) without deformation calibrate the detection thresholds, and two further held-out paths (H1, H2) are evaluated only after thresholds are frozen; path V was used during development.
Controlled conditions isolate one factor each: the rig, the camera or the lamp translated by 5--10\,cm, and lamp intensity +10\%.
Separately, we bend the axis of a 36\,m tunnel (\cref{sec:exp_bend}).

\paragraph{Methods and metrics.}
We compare Diff-GS and Diff-GS-L with differencing of independent per-epoch PGSR models of the same size (\emph{Independent}) and with classical differencing of the same stereo depth fused into a point cloud or a TSDF surface, compared by M3C2~\cite{lague2013m3c2}.
All use the same images, stereo depth, video poses and sample points.
Amplitude recovery is the median estimate divided by the median true normal displacement on the same valid samples.
Zero-change error is reported per point (P90) or as the RMS of neighbourhood means.
Detection and false-alarm rates use fixed denominators; geometry results average two optimization seeds, monitoring results report mean $\pm$ sample standard deviation over three.

%% file: sec/5_geometry.tex
\section{Metric Reference Reconstruction}
\label{sec:exp_geometry}

\begin{table*}[t]
\centering\small
\setlength{\tabcolsep}{3.6pt}
\begin{tabular}{@{}l cc ccc cc ccc ccc@{}}
\toprule
 & \multicolumn{2}{c}{E0 (mono)} & \multicolumn{3}{c}{Raw SGM} & \multicolumn{2}{c}{2DGS + depth} & \multicolumn{3}{c}{Diff-GS-L reference} & \multicolumn{3}{c}{Diff-GS reference (PGSR)} \\
\cmidrule(lr){2-3}\cmidrule(lr){4-6}\cmidrule(lr){7-8}\cmidrule(lr){9-11}\cmidrule(l){12-14}
Tunnel & Med. & P90 & Med. & P90 & Cov. & Med. & P90 & Med. & P90 & Cov. & Med. & P90 & $<$5\,cm \\
\midrule
Low working & 3.35 & 20.96 & 0.95 & 8.89 & 44.8 & 3.39 & 49.36 & 1.40 & 7.71 & 96.2 & 1.14 & 6.86 & 84.7 \\
Narrow bend (R) & 2.70 & 20.01 & 1.17 & 9.92 & 43.9 & 4.11 & 57.19 & 1.31 & 9.34 & 94.9 & 1.03 & 6.52 & 85.0 \\
Narrow S-curve & 3.11 & 21.08 & 1.37 & 10.06 & 43.4 & 3.66 & 58.02 & 1.44 & 9.85 & 93.9 & 1.13 & 6.57 & 84.5 \\
Straight & 8.68 & 106.59 & 3.60 & 26.00 & 39.7 & 4.98 & 47.21 & 2.80 & 18.06 & 85.1 & 1.98 & 9.63 & 76.1 \\
Single bend (W) & 8.63 & 119.80 & 3.36 & 21.23 & 41.0 & 5.18 & 56.71 & 3.05 & 29.65 & 85.7 & 1.87 & 9.85 & 77.3 \\
S-curve & 9.53 & 154.99 & 3.29 & 20.57 & 41.3 & 4.72 & 66.06 & 2.90 & 30.08 & 84.5 & 2.00 & 10.46 & 76.9 \\
U-turn & 10.83 & 134.47 & 3.40 & 21.58 & 40.5 & 4.76 & 63.21 & 3.07 & 22.93 & 86.0 & 1.91 & 9.93 & 75.9 \\
\bottomrule
\end{tabular}
\caption{Single-epoch depth error (cm) and coverage (\%) on 12 camera-A test views per tunnel, controlled materials, mean of two seeds. All Gaussian models start from the same stereo points; both references use 10{,}000 Gaussians and 6{,}000 steps. The PGSR reference is evaluated on the pixels valid for all compared models; $<$5\,cm: fraction of all ground-truth pixels within 5\,cm (Diff-GS-L: 54--81\%). Coverage of PGSR is above 99.7\%, that of E0 93.5--95.3\%.}
\label{tab:formal}
\end{table*}

\begin{figure*}[t]
\centering
\includegraphics[width=\textwidth]{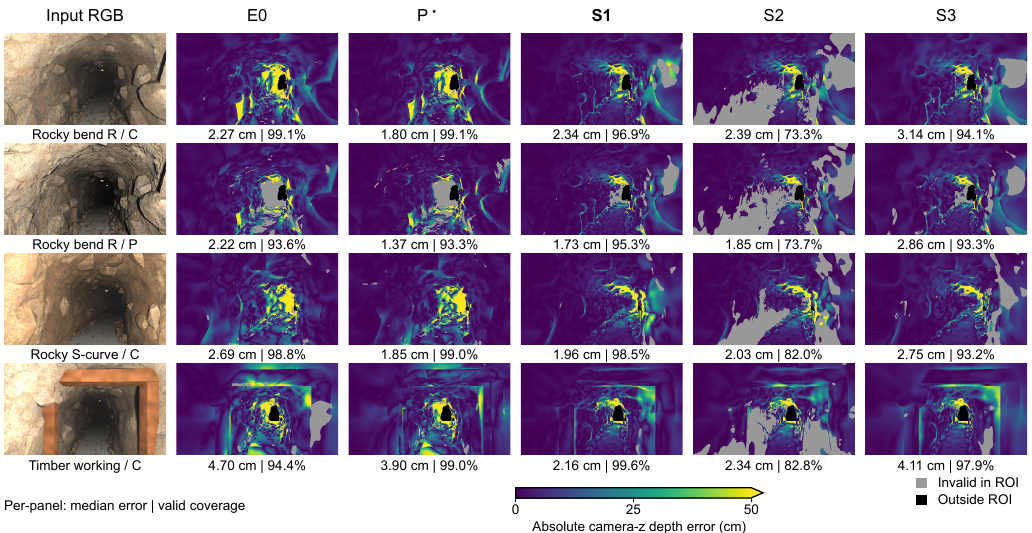}
\caption{Reconstruction on rough-rock and timber-supported tunnels at a shared test view (0006, camera A, seed 1). Numbers: per-view median error and coverage; gray: invalid predictions; black: outside the evaluation region. Shared error scale: 0--50\,cm; RGB gamma: 2.2. C/P: controlled/PBR materials. Fig.~3 was rendered from models trained with the original SGM penalties (200/800) and still shows the shadow variants S2/S3; its per-view numbers do not match \cref{tab:formal}.}
\label{fig:qualitative}
\end{figure*}

\label{sec:exp_formal}
\label{sec:exp_illum}
\Cref{tab:formal} and \cref{fig:qualitative} compare single-epoch reconstructions; E0 is a monocular light-aware model without stereo.
The PGSR reference of Diff-GS is the most accurate Gaussian model: median 1.0--2.0\,cm, with 76--85\% of all pixels within 5\,cm and near-complete coverage; with densification and 30{,}000 steps its median drops to 0.3--1.0\,cm.
The light-aware reference reaches a median of 1.3--1.4\,cm in narrow and 2.8--3.1\,cm in wide tunnels.
Its light model matters for monocular geometry: in a short-channel ablation, replacing free view-dependent colour by \cref{eq:formation} lowers the median error from 15.85 to 4.90\,cm (69\%, five seeds).
The long tail is dominated by distance: about 92\% of the worst 10\% of monocular pixels lie 4--10\,m from the camera, where the lamp's irradiance is 4--25 times weaker than at 2\,m, and stereo shortens this tail (P90 from 107--155 to 18--30\,cm in wide tunnels).
On the 84 sealed pose pairs the light-aware median is 1.3--2.6\,cm.
Among other Gaussian methods with the same initialization and supervision, 2DGS~\cite{huang20242d} has a P90 of 47--66\,cm and GOF~\cite{yu2024gof} a median of 12--21\,cm; DarkGS~\cite{zhang2024darkgs}, evaluated on W and R, places 3--5\% of pixels within 5\,cm.

\label{sec:exp_stereo}
\paragraph{Stereo-matching bias.}
The direction-dependent SGM bias (\cref{sec:stereo}) is carried into the Gaussians through initialization and supervision.
With the reduced penalties, the median error of the light-aware reference drops from 1.8--5.9 to 1.3--3.1\,cm across the seven tunnels, and median and P90 improve in all 18 scene--seed pairs.
As \cref{sec:exp_monitor} shows, single-epoch accuracy does not determine how well change can be detected.

%% file: sec/6_monitoring.tex
\begin{figure*}[t]
\centering
\includegraphics[width=0.92\textwidth,trim=60 0 0 10,clip]{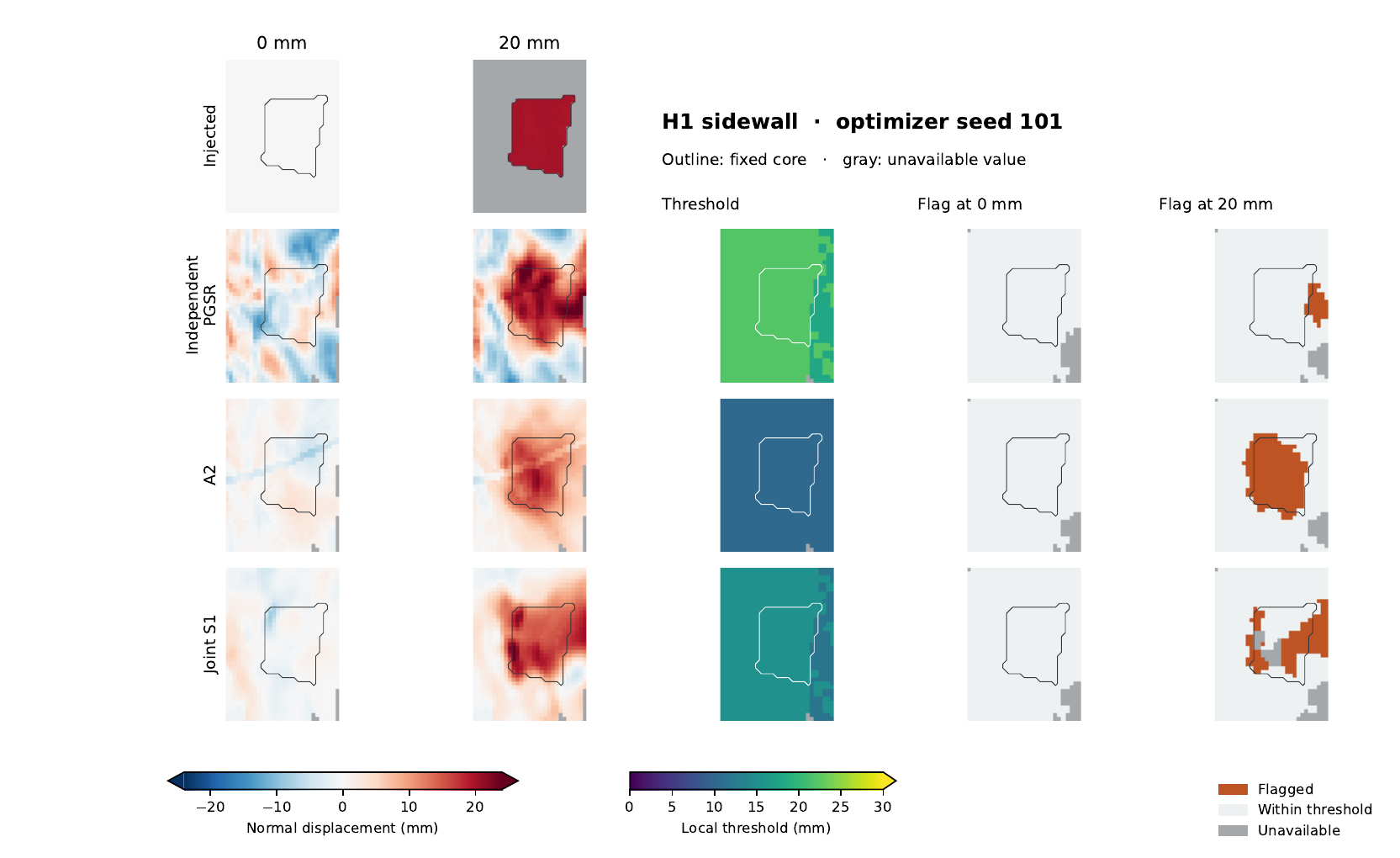}
\caption{Change on the W side wall after a revisit along the held-out path H1 (one optimization run, seed 101). Rows: ground-truth bump, Independent PGSR differencing, Diff-GS, Diff-GS-L. Columns: measured normal displacement for 0 and 20\,mm, each method's calibrated local threshold, and flagged samples. Outline: evaluation core; gray: unavailable.}
\label{fig:detection}
\end{figure*}

\section{Multi-Epoch Monitoring}
\label{sec:exp_monitor}

Unless stated otherwise, results are on the W side wall with poses estimated from video.

\subsection{Differential versus independent estimation}
\label{sec:exp_joint}

\begin{table}[t]
\centering\small
\setlength{\tabcolsep}{2.4pt}
\begin{tabular}{@{}llcccc@{}}
\toprule
 & & \multicolumn{2}{c}{Zero-change P90} & Recov. & Detected \\
Path & Method & core & near field & 20\,mm, \% & 20\,mm, \% \\
\midrule
Same & Independent & 8.5 & 18.4 & $82\pm22$ & $18\pm19$ \\
 & Diff-GS & 3.6 & 9.6 & $66\pm5$ & $\mathbf{84\pm5}$ \\
 & Diff-GS-L & \textbf{2.4} & \textbf{3.7} & $72\pm6$ & $40\pm5$ \\
\midrule
H1 & Independent & 9.4 & 19.7 & $90\pm17$ & $15\pm19$ \\
 & Diff-GS & 4.2 & 10.3 & $71\pm1$ & $\mathbf{88\pm10}$ \\
 & Diff-GS-L & \textbf{2.7} & \textbf{7.0} & $75\pm4$ & $42\pm9$ \\
\midrule
H2 & Independent & 13.7 & 21.6 & $102\pm16$ & $31\pm27$ \\
 & Diff-GS & 4.7 & 10.2 & $75\pm4$ & $\mathbf{93\pm7}$ \\
 & Diff-GS-L & \textbf{2.5} & \textbf{6.9} & $69\pm4$ & $30\pm5$ \\
\bottomrule
\end{tabular}
\caption{W side wall, three optimization seeds. Independent and Diff-GS share the same PGSR reference fits. P90 in mm on samples valid for all three methods; detection on the 414 core samples, 10\,cm radius, each method with its own thresholds calibrated on CAL1/CAL2.}
\label{tab:diff}
\end{table}

\Cref{tab:diff} isolates the estimation strategy.
Independent and Diff-GS use the same PGSR reference fits, model size and inputs; the only difference is whether a revisit is reconstructed from scratch or as a normal displacement of the frozen reference.
Differential estimation lowers the zero-change P90 by a factor of 2.2--2.9 on the core and of about two over the near field, and raises detection of a 20\,mm change from 15--31\% to 88--93\% on the held-out paths, with no false alarm on the core.
Independent fits each carry their own offset of $-2$ to $+9$\,mm on the unchanged wall.
This offset is of the order of the signal: the amplitude of a 5\,mm bump is read as 26--176\% across runs, and the calibrated threshold (median 22.0\,mm, Diff-GS 10.3\,mm) exceeds a 20\,mm change.
Diff-GS reads the same 20\,mm bump at $71\pm1\%$ on H1.
The same holds for the light-aware backbone: on 81{,}254 near-field points, independent light-aware models give a zero-change P90 of 24.5--31.8\,mm, Diff-GS-L 3.5--8.9\,mm.

Both differential variants absorb a change of lamp intensity.
Raising it by 10\% along an identical path changes the core zero-change P90 by 0.10$\pm$0.21\,mm for Diff-GS and 0.13$\pm$0.15\,mm for Diff-GS-L, which recovers the intensity ratio as 1.098$\pm$0.003 (true 1.100); independent PGSR changes by 1.3$\pm$1.1\,mm, while independent light-aware models, which follow the brightness-dependent stereo depth, report 39.2$\pm$4.3\,mm more apparent displacement over the near field.

Diff-GS-L has the lowest per-point noise but detects only 30--42\%.
\Cref{sec:exp_threshold} shows why.

\subsection{Detection limits}
\label{sec:exp_limits}

\begin{table}[t]
\centering\small
\setlength{\tabcolsep}{2.8pt}
\begin{tabular}{@{}llccccc@{}}
\toprule
 & & $\tau$ & False & \multicolumn{3}{c}{Detected, \%} \\
\cmidrule(l){5-7}
Wall, path & Method & mm & al., \% & 5\,mm & 10\,mm & 20\,mm \\
\midrule
W, H1 & Diff-GS & 10.3 & 3.7 & 0 & 5 & \textbf{88} \\
 & Diff-GS-L & 15.1 & 4.7 & 0 & 1 & 42 \\
W, H2 & Diff-GS & 10.3 & 3.7 & 0 & \textbf{12} & \textbf{93} \\
 & Diff-GS-L & 15.1 & 3.7 & 0 & 0 & 30 \\
\midrule
R, H1 & Diff-GS & 4.9 & \textbf{1.1} & 49 & 92 & \textbf{99} \\
 & Diff-GS-L & 2.9 & 6.9 & \textbf{68} & \textbf{94} & 98 \\
R, H2 & Diff-GS & 4.9 & \textbf{0.7} & 29 & \textbf{91} & \textbf{99} \\
 & Diff-GS-L & 2.9 & 6.1 & \textbf{48} & 90 & 98 \\
\bottomrule
\end{tabular}
\caption{Detection on held-out paths, mean of three seeds; denominators 414 (W) and 336 (R) fixed samples. $\tau$: median calibrated threshold. False al.: zero-change false alarms on near-field neighbourhoods (W; none on the core) or on the wall samples (R). W and R use their pre-registered neighbourhood-support rules.}
\label{tab:limits}
\end{table}

\Cref{tab:limits,fig:detection} show what can be detected and where.
The limit follows the local threshold.
On the W wall of a wide tunnel, Diff-GS detects 20\,mm on 88--93\% of the samples, 10\,mm on 5--12\% and 5\,mm on none: the detection limit lies between 10 and 20\,mm.
On the R wall of a narrow tunnel, closer to the camera and the lamp, thresholds drop to 3--5\,mm; Diff-GS detects 10\,mm on 91--92\% at a false-alarm rate of about 1\%.
Diff-GS-L detects more of a 5\,mm change on R (48--68\% versus 29--49\%), but its zero-change false-alarm rate there (6--7\%) exceeds the 5\% calibration target, so the two are not compared at equal risk; 5\,mm detection also varies strongly between runs (SD 14--47 points).
Amplitudes are underestimated: Diff-GS recovers 70--75\% of a 20\,mm bump on W and 82--87\% on R, Diff-GS-L 69--75\%.
A 20\,cm radius trades resolution for support: Diff-GS then detects a 20\,mm change on 85--87\% of W and Diff-GS-L on 47--48\%.

\subsection{Comparison with classical differencing}
\label{sec:exp_detect}

\begin{table}[t]
\centering\small
\setlength{\tabcolsep}{2.2pt}
\begin{tabular}{@{}lccccc@{}}
\toprule
 & Recov. & Zero & False & \multicolumn{2}{c}{Detected, \%} \\
\cmidrule(l){5-6}
Method & \% & RMS & al., \% & 10\,mm & 20\,mm \\
\midrule
Point cloud + M3C2 & 88 & 4.1 & 4.8 & 0 & 0 \\
TSDF + M3C2 & 96 & 15.0 & 4.7 & 0 & 0 \\
Independent & $90\pm16$ & 8.7 & 5.2 & $2\pm2$ & $31\pm27$ \\
Diff-GS & $70\pm1$ & 6.1 & \textbf{3.5} & $\mathbf{12\pm15}$ & $\mathbf{93\pm7}$ \\
Diff-GS-L & $75\pm4$ & \textbf{3.9} & 3.8 & 0 & $30\pm5$ \\
\bottomrule
\end{tabular}
\caption{W side wall. Recovery of a 20\,mm bump on 408 samples valid for all methods and zero-change RMS (mm) of 10\,cm neighbourhood means on 23{,}552 near-field centres, both on path H1; false alarms on 24{,}182 common surface centres and detection on the 414 core samples on path H2. Point cloud and TSDF are deterministic.}
\label{tab:methods}
\end{table}

\Cref{tab:methods} compares with classical point-cloud differencing: the same stereo depth maps are fused per epoch into a point cloud or a TSDF surface and compared with M3C2~\cite{lague2013m3c2}.
These baselines recover more of the amplitude, and the point cloud has a low zero-change RMS, but their calibrated thresholds (median 48 and 83\,mm) exceed the signal and neither detects any change.
On the 364 core samples supported by all five methods, Diff-GS detects 92\% of a 20\,mm change, Diff-GS-L 34\%, Independent 30\%.
The analytic level of detection of M3C2 does not substitute for calibration: it flags 53\% and 67\% of the unchanged core.
Neither single-epoch accuracy (\cref{tab:formal}), nor zero-change error, nor amplitude recovery predicts detection.

\subsection{What sets the noise floor}
\label{sec:exp_reg}
\label{sec:exp_revisit}

\begin{table}[t]
\centering\small
\setlength{\tabcolsep}{3pt}
\begin{tabular}{@{}lccc@{}}
\toprule
Second epoch & Abs.\ P90 & Rel.\ P90 & $\Delta$ zero-change P90 \\
 & mm & mm & video $-$ GT pose, mm \\
\midrule
Identical repeat & 19.19 & 1.12 & $-0.16\pm0.07$ \\
Rig shifted 10\,cm & 19.17 & 2.04 & $-0.10\pm1.72$ \\
Varying path V & 19.30 & 2.77 & $+0.15\pm1.03$ \\
\bottomrule
\end{tabular}
\caption{Vision-only registration. Abs.: camera-centre error w.r.t.\ ground truth with only the origin aligned; Rel.: error of the epoch-$k$ pose relative to the reference pose at the same progress along the path; $\Delta$: change of the Diff-GS-L zero-change P90 on 85{,}142 near-field points when ground-truth poses are replaced by video poses (three seeds).}
\label{tab:reg}
\end{table}

\paragraph{Registration} is not the bottleneck (\cref{tab:reg}).
The absolute camera error of about 19\,mm belongs to the reference map and is shared by all epochs; the relative pose between epochs is accurate to 1.1--2.8\,mm and 0.02--0.05$^\circ$, and replacing ground-truth by video poses changes the zero-change P90 by less than 0.2\,mm on average.

\paragraph{The revisit.}
The two variants respond differently to a change of path.
For Diff-GS the zero-change P90 is nearly the same on an identical and on a new path (near field 9.6 versus 10.2--10.3\,mm): its floor is set by the fit itself.
For Diff-GS-L it is low on an identical path (3.7\,mm) and roughly doubles on a new one (6.9--7.0\,mm).
Moving camera and lamp separately attributes this increase to the viewpoint: translating only the camera by 10\,cm adds 7.7$\pm$1.3\,mm to the near-field P90, translating only the lamp 2.3$\pm$0.3\,mm.
The pseudo-change is reproducible for a given viewpoint change (rig-shift and camera-only fields correlate at 0.90) but does not transfer between paths: subtracting the field calibrated on a rig shift raises the zero-change RMS on H1 from 3.95$\pm$0.23 to 6.38$\pm$0.19\,mm, and all 60 directed transfers we tested increase the error.
Camera-only, lamp-only and field-transfer results are for Diff-GS-L only.

\subsection{Why the calibrated thresholds differ}
\label{sec:exp_threshold}
A threshold at the 95th percentile is set by the tail of the zero-change distribution, not by its typical value.
On the stratum that contains 405 of the 414 core samples, the calibrated percentile of Diff-GS varies little across the six calibration runs (two paths, three seeds; 9.3--10.5\,mm), whereas that of Diff-GS-L ranges from 9.3 to 17.6\,mm and is higher in five of six.
The worst run of Diff-GS-L has its tail at centres with sparser support (9.3 versus 12.3 neighbours).
Spatial averaging does not explain the difference: doubling the radius reduces the RMS by 6\% for Diff-GS and 10\% for Diff-GS-L.
The run-to-run variation of the Diff-GS-L tail thus inflates its threshold and costs more detection than its lower median noise gains: for detection, a stable tail matters more than a low median.

\subsection{Other surfaces and global deformation}
\label{sec:exp_bend}
For Diff-GS-L, 20\,mm roof sag and floor heave on W are recovered at 91\% and 85\% on H1.
On the opposite wall of W, which falls in the image band where left-referenced SGM has no output, the light-aware reference has a surface error of 180\,mm (P90) and monitoring fails (recovery $1\pm35\%$).

Bending the axis of a 36\,m tunnel horizontally by 50\,mm over 4\,m, with an identical camera path, changes the estimated camera poses by 133\,mm (P90): registration to the reference map interprets motion of the observed wall as camera motion and absorbs it, and bending moves wall points largely along the tunnel, which a normal displacement cannot express.
Measuring axis deformation therefore requires a datum: stable anchors or a gravity reference.

%% file: sec/7_discussion.tex
\section{Discussion and Conclusion}
\label{sec:discussion}
\label{sec:conclusion}
We studied Gaussian splatting as a measuring instrument for surface change in dark confined spaces.
Diff-GS freezes a metric reference, estimates only normal displacements and calibrates local thresholds on zero-change revisits.
On held-out revisit paths it detects 20\,mm wall changes on 88--93\% of a wide-tunnel wall and 10\,mm changes on 91--92\% of a narrow-tunnel wall, where differencing independent reconstructions or classical point clouds largely fails.
Neither single-epoch accuracy, nor per-point zero-change error, nor amplitude recovery predicts detection; what matters is a calibrated noise tail that is stable across revisits.
Treating radiance-field change as a measurement, with a locally calibrated level of detection, is the step from rendering to monitoring.

\paragraph{Limitations.}
The deformation experiments are synthetic, and the real-data tests cover the light-aware reconstruction only; physically measured deformation is the next validation step.
On walls of wide tunnels the detection limit lies between 10 and 20\,mm, and amplitudes are underestimated by 13--34\%.
Global deformation of the tunnel axis requires a stable datum.